%% file: main.tex
\documentclass{article}
\usepackage{microtype,graphicx,booktabs}
\usepackage[hyperfootnotes=false]{hyperref}

\usepackage[preprint]{icml2027}
\usepackage{amsmath,amssymb}
\hypersetup{
  pdfauthor={Yanlin Liu, Zhicheng Li},
  pdfsubject={Preprint on prediction regions for multi-step forecasting},
  pdfkeywords={conformal prediction, trajectory forecasting, prediction regions, tail coverage}
}
\renewcommand{\toptitlebar}{\hrule height1pt \vskip 14pt}
\renewcommand{\bottomtitlebar}{\vskip 13pt \hrule height1pt \vskip 12pt}
\makeatletter
\renewcommand{\printAffiliationsAndNotice}[1]{%
  \global\icml@noticeprintedtrue
  \begin{center}
    \begin{tabular*}{\textwidth}{@{\extracolsep{\fill}}cc@{}}
      \makebox[.45\textwidth]{\bfseries Yanlin Liu} &
      \makebox[.45\textwidth]{\bfseries Zhicheng Li}\\[2pt]
      \small The University of Hong Kong &
      \small The University of Texas at Austin
    \end{tabular*}\par
    \vspace{4pt}{\small\itshape Preprint, December 2026\par}
  \end{center}%
}
\makeatother
\icmltitlerunning{The Geometry of Tail Coverage in Multi-Step Forecasting}
\newcommand{\assetpath}{}
\begin{document}
\twocolumn[
\icmltitle{The Geometry of Tail Coverage in Multi-Step Forecasting}
\printAffiliationsAndNotice{}
\vskip 6pt
]
\raggedbottom
\input{front_matter}

\input{problem}
\input{method}
\input{related}
\input{experiments}
\input{discussion}
\label{lastmain}
\clearpage
\input{statements}

\begingroup\raggedright
\bibliographystyle{icml2027}
\bibliography{refs,geometry_refs}
\endgroup
\onecolumn
\appendix
\input{experiment_tables/supplement}
\end{document}

%% file: front_matter.tex
\begin{abstract}
A prediction region can meet its overall coverage target yet miss every trajectory with a large forecast error.
On Argoverse, only 0.56\% of test trajectories cross the large-error boundary, but our shared-shape baseline (TAG-Fixed) allocates over 99.99\% of its prediction volume beyond that boundary.
Tail-Aware Geometry (TAG) learns the directions in which large errors concentrate and fits a separate ellipsoid to them, using the same coverage target for ordinary and large errors.
Because TAG keeps only the part of this ellipsoid outside the boundary, a smaller ellipsoid can yield a larger prediction region even at the same calibration rank.
Projection bounds let us prove, without numerical integration, that on one Drone fit the same shape saves volume at one rank and increases it at the next.
On Argoverse, TAG and TAG-Fixed pass our primary checks and cover exactly the same test paths at 16 targets. Volumes tie at ten, and reshaping alone saves 35--77\% at the other six.
\par\smallskip
\begingroup
\footnotesize
\noindent\textbf{AI disclosure.} \input{ai_disclosure}\par
\endgroup
\end{abstract}
\vspace{-0.12in}

\section{Introduction}\label{sec:intro}
The more water a reservoir stores for the dry season, the less room it has for the next storm.
Operators must decide how much water to release today without knowing how much will flow in over the next few days.
They can compare release plans across a range of possible inflow trajectories \citep{delaney2020}.

A prediction region describes a set of plausible trajectories.
Suppose the point forecast substantially underestimates inflow for several days in a row.
The region issued today may still contain the entire observed trajectory.
\emph{How often does a prediction region cover the true trajectory when the point forecast is far off?}

For exchangeable examples, conformal prediction gives a finite-sample guarantee on overall coverage \citep{lei2018}.
CopulaCPTS models dependence across forecast steps to construct a region for the entire trajectory \citep{sun2024}.
Overall coverage counts small and large errors together.
If large errors are rare enough, a region can miss every trajectory with a large error and still meet its overall target.

\input{title_figure}
A large forecast error need not come from a rare event.
A model may track a major flood closely yet miss a modest rise in river flow.
In Figure~\ref{fig:tag-hero}a, a car turns more sharply than predicted.
We use past errors to set a separate threshold for each forecast step.
A path is a \emph{tail~trajectory} if the error magnitude at any step reaches or exceeds that step's threshold.

On CAMELS-US, two nominal calibration rules both cover 89.72\% of river-flow trajectories.
A single cutoff misses all 2,125 tail trajectories.
Separate cutoffs cover 1,980 more tail trajectories and 1,980 fewer ordinary ones (Appendix~\ref{app:derivations}).
Overall coverage hides this exchange, while tail coverage alone hides the loss on ordinary paths.
We therefore require both rates to meet the same target.

Meeting both targets can be costly.
Applying the larger tail cutoff to every path expands the ellipsoid in every direction (Figure~\ref{fig:tag-hero}b).
In \(d\) dimensions, stretching each axis by a factor of \(r\) multiplies the volume by \(r^d\).
Group-conditional calibration lets us use a smaller cutoff for ordinary paths \citep{vovk2012}.
Comparing each candidate path with the point forecast tells us which cutoff applies.
We clip each ellipsoid to its own side of the large-error boundary.
With a shared shape, this removes the white band inside the dotted circle but leaves the outer region unchanged (Figure~\ref{fig:tag-hero}c).
\emph{Can we reshape this outer region to save space while meeting both coverage targets (Figure~\ref{fig:tag-hero}d)?}

On Argoverse, \textbf{only 0.56\% of test trajectories} cross the large-error boundary.
Yet with a shared shape, \textbf{over 99.99\% of the prediction region's volume} lies beyond it after clipping.
Any one of the five forecast steps suffices to prove this bound at all 46 targets from 50\% to 95\%, without numerical integration (Proposition~2 and Appendix~\ref{app:derivations}).
If large errors concentrate in some directions, we may be able to shrink the region in others.

Consider a two-day inflow forecast.
Underestimating inflow by \(a>0\) on both days gives \((a,a)\).
Overestimating by \(a\) on day two instead gives \((a,-a)\).
The daily errors have the same magnitudes, yet the vectors are \(90^\circ\) apart.
Suppose large errors cluster more tightly along the first direction than errors do overall.
Raising the cutoff scales both axes of an ellipse by the same factor.
A separate tail shape lets us change their length ratio.

A shared ellipse can already stretch along the first direction if daily errors move together.
Local ellipsoids estimate this dependence from similar inputs \citep{messoudi2022}.
Other methods learn shapes by minimizing volume \citep{braunJASA}.
We ask whether large errors still favor certain directions once we account for this dependence.
Region size can also vary from one forecast to the next.
Normalized conformal prediction uses the input to estimate the typical error magnitude and scales the region accordingly \citep{lei2018}.
\emph{Geometry} determines which directions get more room.
\emph{Scale} determines how much room each forecast needs.

We introduce \textbf{Tail-Aware Geometry (TAG)}.
TAG whitens training residuals so their overall spread is roughly equal in every direction.
The tail residuals alone may still extend farther in some directions.
Imagine rotating a line about the origin and projecting each tail residual onto it (Figure~\ref{fig:tag-geometry}).
The direction with the largest mean squared projection defines the longest axis of the tail ellipsoid.
With few tail examples, this estimate can be noisy.
TAG therefore tries different degrees of shrinkage toward the shared shape and can retain the shared shape itself.
For each input, TAG scales both ellipsoids by the same factor.

Which shape gives the smallest prediction region after calibration?
With the ordinary part fixed, only the volume beyond the large-error boundary matters.
A long, narrow ellipsoid can extend well beyond the boundary while a larger, rounder one lies mostly inside it.
\textbf{Even at the same calibration rank, a smaller tail ellipsoid can yield a larger prediction region after clipping.}

We project each ellipsoid onto individual forecast steps to bound the volume left after clipping.
Crossing any one threshold puts the whole path outside the boundary, so each step gives a lower bound.
Summing the stepwise upper bounds covers every path outside the boundary, though it may count some more than once.
If one shape's upper bound falls below the other's lower bound, we know which region is smaller without numerical integration.
On one Drone fit, these bounds show that the same tail shape yields a smaller region than the shared shape at rank 39 and a larger one at rank 40.
The bounds compare shapes after calibration, but TAG must choose a shape beforehand.
Because the ordering can change with rank \citep{wu2026matched}, TAG uses out-of-fold (OOF) training scores to estimate clipped volumes at the ranks expected at deployment.
An independent calibration set determines the final cutoffs.

We make three contributions.
\newline\textbullet\enspace \textbf{When reshaping helps.}
We derive an exact condition for volume savings that separates the effects of shape, calibration, and clipping.
With the ordinary region fixed, the initial share of volume outside the boundary limits the relative savings.
\newline\textbullet\enspace \textbf{Choosing a tail shape.}
TAG uses estimated volume after clipping to decide how far the tail shape should depart from the shared shape.
For i.i.d. paths, independent calibration at valid group ranks guarantees both overall and tail coverage with high probability.
\newline\textbullet\enspace \textbf{Evidence from ten domains.}
Scale accounts for most of the savings on CAMELS-US and PeMS-BAY.
On Argoverse, reshaping alone cuts volume by 35--77\% at six coverage targets where TAG and the shared-shape baseline cover exactly the same test paths.

%% file: ai_disclosure.tex
We used OpenAI tools, including Codex, to help frame research questions, review prior work, and design experiments.
They also helped us derive bounds, write code, interpret results, prepare figures, and draft and revise the paper.
We chose a fixed-scale comparison to isolate the effect of shape.
Scripts checked data splits, table entries, and selected volume bounds.
We take full responsibility for the paper.

%% file: title_figure.tex
\begin{figure*}[t]
\centering
\input{hero_style_proofs/compact_case/fig1_caption}%
\includegraphics[width=0.92\linewidth]{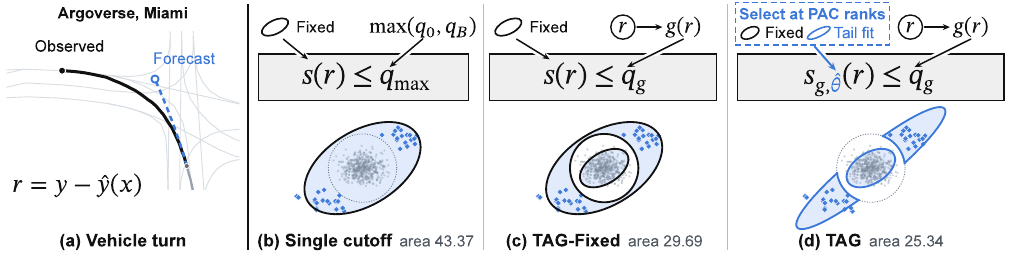}
\caption{\TAGHeroCaption}\label{fig:tag-hero}
\end{figure*}

%% file: hero_style_proofs/compact_case/fig1_caption.tex
\newcommand{\TAGHeroCaption}{%
  \textbf{Where does the cost of tail coverage come from?}
  (a) A car turns more sharply than forecast.
  (b--d) At 90\% tail coverage in a simulation, separate cutoffs trim the ordinary region (b$\rightarrow$c) and reshaping reduces tail area (c$\rightarrow$d).
  The dotted circle separates ordinary errors (gray dots) from tail errors (blue diamonds).
  The two outer lobes in (d) follow the directions in which large errors concentrate.}

%% file: problem.tex
\input{tag_geometry/figure}
\section{Preliminaries and Problem Setup}
\label{sec:setup}
\subsection{Tail Trajectories and Coverage}
In the two-day inflow example, a large error on either day puts the path in the tail.
Coverage requires the region to contain the observed pair of inflows.

Given input \(x\), let \(r_h=y_h-\hat y_h(x)\) denote the error at step \(h\).
Write the \(H\) errors as \(r=(r_1,\ldots,r_H)\).
We set \(b_h\) at the 99th percentile of \(\|r_h\|_2\) across reference trajectories.
All methods and targets use the same thresholds (Appendix~\ref{app:derivations}).

A path is in the tail if \(\|r_h\|_2\ge b_h\) at any step.
Ordinary residuals form \mbox{\(D_x=\{r:\|r_h\|_2<b_h\text{ for all }h\}\)} and tail residuals form its complement \(D_x^c\).
In the two-day example, \(D_x\) is a rectangle.
In general, it is a product of Euclidean balls, one per step.

A residual region \(C(x)\) covers a path if \(r\in C(x)\).
After calibration, overall and tail coverage are
\[
 \begin{aligned}
 p&=\Pr\{r\in C(X)\},\\
 p_B&=\Pr\{r\in C(X)\mid r\in D_X^c\}.
 \end{aligned}
\]
We seek small expected volume \(\mathbb E_X[|C(X)|]\) in the original coordinates.
Both rates must reach the same target \(c\) with confidence \(1-\delta\) over the calibration sample.
Our probably approximately correct (PAC) objective is
\mbox{\(\Pr_{\mathrm{cal}}\{p\ge c,\ p_B\ge c\}\ge 1-\delta.\)}
Overall coverage is a weighted average of ordinary and tail coverage.
Thus it suffices to reach \(c\) separately in each group.

\subsection{Group-Conditional Calibration}
\label{sec:issued}
For a candidate path \(y'\), the residual \(r=y'-\hat y(x)\) determines which of two fixed cutoffs applies.
Let \(K_{g,x}(q)=\{r:s_{g,\theta,x}(r)\le q\}\) for ordinary (\(g=0\)) and tail (\(g=B\)) errors.
We clip each region to its side of the boundary and issue \(\hat y(x)+C_\theta(x)\), where
\begin{equation}
 C_\theta(x)=
 \underbrace{D_x\cap K_{0,x}(q_0)}_{\text{ordinary}}
 \,\cup\,
 \underbrace{D_x^c\cap K_{B,x}(q_B)}_{\text{tail}}.
 \label{eq:s5-issued}
\end{equation}
\textbf{Where does grouping save volume?}
In Figure~\ref{fig:tag-hero}b--c, both groups share score regions \(K_x(q)\) with \(q_B\ge q_0\).
Panel b applies \(q_B\) everywhere.
Panel c uses \(q_0\) inside the dotted circle, removing the white band with scores in \((q_0,q_B]\).
Its volume is \(\lvert D_x\cap(K_x(q_B)\setminus K_x(q_0))\rvert\).
Outside, the score and cutoff are unchanged, so the same candidates pass.
The tail shape and cutoff determine the exterior volume.

\subsection{PAC Calibration}
For a fixed shape, the cutoff determines how far the tail region extends.
We sort the \(n_g\) scores in group \(g\) from smallest to largest.
Standard conformal calibration uses rank \(\lceil(n_g+1)c\rceil\), guaranteeing coverage on average over calibration samples.
For group coverage \(c\) with confidence \(1-\delta_g\), the PAC rule requires rank \(k\) to satisfy
\begin{equation}
 \Pr\{\operatorname{Bin}(n_g,c)\ge k\}\le\delta_g .
 \label{eq:rank}
\end{equation}
With fewer scores, even the maximum is more likely to fall below the population \(c\)-quantile.
At rank \(n_g\), Eq.~\eqref{eq:rank} becomes \(c^{n_g}\le\delta_g\).
TAG uses the smallest admissible tail rank. At \(c=.90\) and \(\delta_B=.025\), this is 96 of 100 tail scores but 36 of 36.
\textbf{A single extreme residual can therefore determine the extent of the entire tail region.}
See Section~\ref{sec:guarantees} and Appendix~\ref{app:derivations} for other ranks and fallback rules.

%% file: tag_geometry/figure.tex
\begin{figure*}[t]
  \centering
  \includegraphics[width=0.80\linewidth]{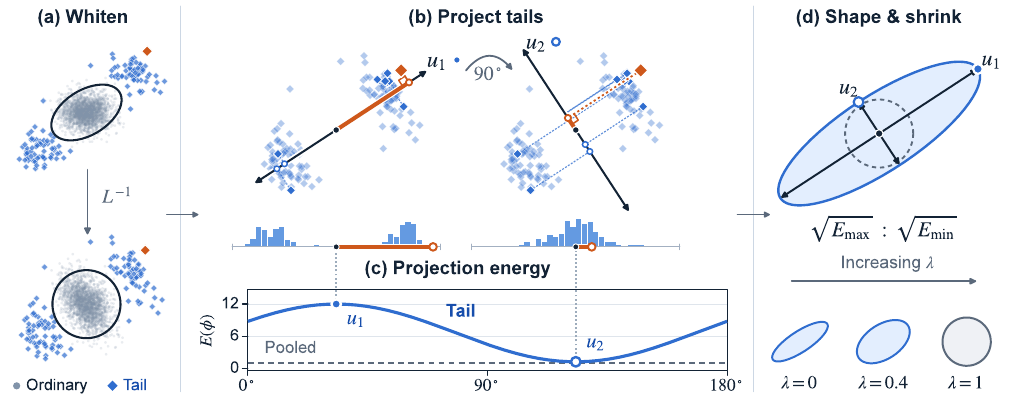}\par
  \caption{\textbf{From tail residuals to a prediction shape.}
  (a) Whiten the simulated residuals from Figure~\ref{fig:tag-hero} while retaining their tail labels.
  (b) Project the same tails onto two axes. Orange tracks one residual and its signed projections in both histograms.
  (c) As the axis rotates, the mean squared projection peaks at \(u_1\) (filled) and reaches its minimum at \(u_2\) (open).
  (d) The square roots of these energies give a \(3.13{:}1\) axis ratio. Increasing \(\lambda\) pulls the ellipse toward the pooled circle.}
  \label{fig:tag-geometry}
\end{figure*}

%% file: method.tex
\section{Method: Tail-Aware Geometry}\label{sec:method}
\subsection{Learning Shape and Scale}
\frenchspacing
Even at the same PAC rank, two shapes can yield different cutoffs set by different residuals.
Can we give more room to directions where large errors concentrate?

Scale controls \emph{how much} space a forecast receives.
Ridge regression predicts log residual norm from standardized forecast-time features.
We exponentiate the predictions, divide by their training median and clip to \([1/3,3]\) to get \(a(x)\).
As \(\tau\) rises from 0 to 1, scale \(a(x)^\tau\) goes from 1 to \(a(x)\).

Shape controls \emph{where} space goes.
We whiten scaled residuals as \(v=L^{-1}r/a(x)^\tau\) using their regularized second moment \(LL^\top\) over all training paths.
In Figure~\ref{fig:tag-geometry}a, the pooled ellipse becomes a circle, yet tails still cluster diagonally.
The orange point projects farther along \(u_1\) than \(u_2\) (panel b).
For training tails \(\mathcal B\) identified before scaling, define projection energy along unit \(u\) as
\mbox{\(E(u)=\frac{1}{|\mathcal B|}\sum_{i\in\mathcal B}(u^\top v_i)^2=u^\top M u,\)}
where \(M\) is their uncentered second moment after whitening.
Squaring prevents opposite errors from canceling.
As \(u\) rotates, energy peaks at \(u_1\) and is lowest at \(u_2\) (panel c).
Each eigenvector of \(M\) defines an axis. Before shrinkage, its length scales with the square root of its energy.

With few tails, TAG can shrink noisy estimates toward the shared shape.
For \(\theta=(\eta,\lambda,\tau)\),
\begin{align}
 G_\theta &= (1-\lambda)\eta(M)+\lambda I,\nonumber\\
 s_{0,\theta,x}(r)&=\|v\|_2,\quad
 s_{B,\theta,x}(r)=\|G_\theta^{-1/2}v\|_2. \label{eq:scores}
\end{align}
\(\eta\) keeps \(M\) or divides it by its arithmetic or geometric mean eigenvalue (the latter requires full rank in each fold).
A diagonal term keeps \(G_\theta\) invertible (Appendix~\ref{app:protocol}).
In panel d, larger \(\lambda\) makes the ellipse rounder.
At equal norm, longer axes give lower scores.
TAG-Fixed uses \(\lambda=1,\tau=0\) and two cutoffs.
Which shape saves volume after clipping?
\nonfrenchspacing

\subsection{Theoretical Analysis of Volume Savings}
\label{sec:volume}
\frenchspacing
Fix \(a(x)^\tau,L,q_0\) to isolate shape. Calibrate \(G=G_\theta\succ0\) and \(I\) at the same rank on the same paths, with positive finite cutoffs \(q_G,q_I\).
By Eq.~\eqref{eq:scores}, the full ellipsoid is \(K_G(x)=a(x)^\tau q_G LG^{1/2}B_2^d(1)\), where \(B_2^d(1)\) is the unit ball. Eq.~\eqref{eq:s5-issued} keeps only the part outside \(D_x\). At common forecast origins, define the mean exterior volume and retained fraction
\(V_B(G)=\mathbb E_X|K_G(X)\cap D_X^c|,\ \rho_G=\frac{V_B(G)}{\mathbb E_X|K_G(X)|}.\)

\textbf{Proposition 1 (tail volume decomposition).}
For finite mean volumes and \(V_B(I)>0\),
\begin{equation}
 \frac{V_B(G)}{V_B(I)}
 =
 \underbrace{\sqrt{\det G}}_{\text{shape}}\,
 \underbrace{\left(\frac{q_G}{q_I}\right)^d}_{\text{calibration}}\,
 \underbrace{\frac{\rho_G}{\rho_I}}_{\text{clipping}} .
 \label{eq:tail-cost}
\end{equation}
\emph{Proof.} Scale and \(L\) cancel. Thus \(F=\sqrt{\det G}(q_G/q_I)^d\) is the ratio of full volumes at every input and in the mean. Clipping multiplies this ratio by \(\rho_G/\rho_I\). \(\square\)

\textbf{Exact saving criterion.} A smaller ellipsoid can leave more volume outside \(D_x\). With a common ordinary volume \(V_A\), \(V(G)=V_A+V_B(G)\), so \mbox{\(V(G)<V(I)\iff F\rho_G<\rho_I\)}. The original exterior share limits the relative saving.
\begin{equation}
  1-\frac{V(G)}{V(I)}
  =\frac{V_B(I)}{V(I)}
   \left(1-F\frac{\rho_G}{\rho_I}\right).
  \label{eq:whole-saving}
\end{equation}
When this share is near one, exterior and total saving rates nearly match. The shared \(q_0\) affects size but never the sign.

\textbf{Bounds without numerical integration.}
Computing \(\rho\) is harder than computing \(F\). A path leaves \(D_x\) if any step crosses its threshold. Each step gives a lower bound. The sum of their upper bounds covers every crossing.

\textbf{Proposition 2 (projection bounds).}
At unit scale write \(K=AB_2^d(1)\) with nonsingular \(A\) including the cutoff. Let \(A_h\) denote the \(m\) rows for step \(h\). The singular values \(\sigma_{h1}\ge\cdots\ge\sigma_{hm}\) of \(A_h/b_h\) are the projected semiaxes in units of \(b_h>0\).
For a uniform point in the ball, the squared length of its projection onto \(j\) dimensions follows a beta distribution. For \(1\le j\le m\), let
\mbox{\(H_j(x)=\Pr\{\mathrm{Beta}(j/2,1+(d-j)/2)\ge 1/x\}.\)}
Then
\begin{equation}
 \max_{h,j} H_j(\sigma_{hj}^2)\le \rho\le
 \min\{1,\textstyle\sum_h H_m(\sigma_{h1}^2)\}.
 \label{eq:share}
\end{equation}
If \(\sigma_{h1}^2\le(d+2)/(m+2)\), we can tighten that step's upper bound to \(\sum_j H_m(\sigma_{hj}^2)/m\) (Appendix~\ref{app:derivations}).

\textbf{Corollary 1 (two-sided volume test).}
If the intervals \([\ell_I,U_I]\), \([\ell_G,U_G]\) bound the retained fractions, compare \([\ell_I,U_I]\) and \([F\ell_G,FU_G]\) in units of the shared full volume.
\begin{equation}
 \begin{aligned}
 F U_G<\ell_I &\ \Longrightarrow\ V(G)<V(I),\\
 F\ell_G>U_I &\ \Longrightarrow\ V(G)>V(I).
 \end{aligned}
 \label{eq:certificate}
\end{equation}
Overlap is inconclusive. To choose a shape before calibration, TAG estimates clipped volumes on training data alone.
\nonfrenchspacing

\subsection{Model Selection via Out-of-Fold Calibration}
\frenchspacing
Changing the calibration rank can reverse which shape saves volume. We therefore evaluate candidates at the ranks expected at deployment. Since scale also affects the ordinary region, we compare total volume after clipping (Eq.~\eqref{eq:s5-issued}).

To keep calibration independent, we use out-of-fold (OOF) scores from five consecutive training blocks. Each fit excludes its held-out block and paths sharing target observations with it. We estimate group sizes among \(N\) calibration paths from training proportions. If \(m_g\) of \(n\) training paths belong to group \(g\), then \(\widehat n_B=\lfloor Nm_B/n+1/2\rfloor\) and \(\widehat n_0=N-\widehat n_B\). The deployment rule gives rank \(k_g\) at each count. We match the relative rank \(k_g/\widehat n_g\) in each candidate's sorted OOF scores for group \(g\).
\begin{equation}
 j_g=\left\lceil m_g k_g/\widehat n_g\right\rceil,\qquad
 \widehat q_g=s^{\rm OOF}_{g,(j_g)} .\label{eq:oof}
\end{equation}
If deployment requires the largest tail score, we use the largest OOF tail score. With too few projected tails, we skip shape selection and score all OOF paths with \(s_0\).

Each fold sets a nominal cutoff on its training tails. We screen candidates by their median hit rate on held-out tails. We pool each candidate's OOF scores by group for Eq.~\eqref{eq:oof} and apply its cutoffs in all folds. We take the \(d\)th root of each block's mean clipped volume to measure size on a linear scale. The median root \(J\) guides selection.

Algorithm~\ref{alg:tag} starts from TAG-Fixed. We choose normalization and shrinkage at constant scale, then fix both and refit the matrices for each \(\tau\). Each pass selects the eligible candidate with the lowest \(J\). If none qualifies, we keep the current setting. We refit on all training paths.
\nonfrenchspacing

\begin{algorithm}[tb]
\caption{TAG selection and calibration at \(c=.90\)}\label{alg:tag}
\small
\setboolean{ALC@noend}{true}
\begin{algorithmic}[1]
\REQUIRE Training paths \(S\), independent calibration paths \(\mathcal D\).
\item[] \(\mathcal H=\{\mathrm{id},\mathrm{geometric},\mathrm{arithmetic}\}\), \(\Lambda=\{0,.2,.4,.6,.8\}\).
\item[] \(\mathcal T=\{.25,.5,.75,1\}\). Break ties in grid order.
\STATE \(\theta\gets(\mathrm{id},1,0)\). Form five folds on \(S\).
\STATE Project counts and ranks from \(S\) and \(N=|\mathcal D|\) (App.~\ref{app:derivations}).
\IF{each fold has at least one held-out tail and at least nine training paths in each group}
  \IF{\(\widehat n_B\ge36\)}
    \STATE \(\theta\gets\textsc{Select}(\theta,\mathcal H\times\Lambda\times\{0\})\)
  \ENDIF
  \STATE Fix \((\eta,\lambda)\) from \(\theta\). \(\theta\gets\textsc{Select}(\theta,\{(\eta,\lambda)\}\times\mathcal T)\)
\ENDIF
\STATE Refit on \(S\). Calibrate on \(\mathcal D\). If \(n_B<36\), use \(s_0\) and its pooled cutoff on both sides of the boundary.
\STATE \textbf{return} \(\hat y(x)+C_\theta(x)\) from Eq.~\eqref{eq:s5-issued}.
\item[] \vspace{2pt}\textbf{Function} \textsc{Select}\((b,\mathcal G)\)
\FOR{\(\theta'\in\{b\}\cup\mathcal G\)}
  \STATE Fit each fold and compute \(\mathrm{hit}(\theta')\) at nominal cutoffs.
  \STATE Pool OOF scores by group and apply Eq.~\eqref{eq:oof}.
  \STATE Compute \(J_{\theta'}\) from clipped volumes at these cutoffs.
  \STATE Set \(J_{\theta'}=\infty\) for a failed fit, an unavailable rank or any fold's
  mean volume outside \((0,\infty)\).
\ENDFOR
\STATE \(\mathcal E\gets\{\theta'\in\mathcal G:\mathrm{hit}(\theta')\ge.895,\ J_{\theta'}<.995J_b\}\)
\IF{\(J_b<\infty\ \land\ \mathcal E\ne\varnothing\)}
  \STATE \textbf{return} \(\arg\min_{\theta'\in\mathcal E} J_{\theta'}\)
\ENDIF
\STATE \textbf{return} \(b\)
\end{algorithmic}
\end{algorithm}

\subsection{Coverage Guarantees}
\label{sec:guarantees}
\frenchspacing
OOF cutoffs guide selection. With the score functions fixed, TAG sets the final cutoffs on independent calibration paths.

\textbf{Theorem 1 (Simultaneous coverage).} Fix the predictor, tail thresholds and score functions. Assume i.i.d.\ calibration and future paths with positive probability for both groups. In two-group mode, condition on the group counts. For each group \(g\), use a rank \(k_g\) satisfying Eq.~\eqref{eq:rank} or set the cutoff to \(+\infty\) if none exists. With probability at least \(1-\delta_0-\delta_B\) over calibration scores, coverage reaches \(c\) in each group and hence both overall and in the tail.

\emph{Proof.} Let \(t_g\) be the population \(c\)-quantile in group \(g\). Even with ties, a score falls strictly below \(t_g\) with probability at most \(c\). Coverage below \(c\) requires at least \(k_g\) of \(n_g\) calibration scores below \(t_g\). By independence, Eq.~\eqref{eq:rank} bounds this risk by \(\delta_g\) \citep{wilks}. An infinite cutoff covers its group. A union bound gives both guarantees simultaneously. Overall coverage is a weighted mean of the two rates. \(\square\)

\textbf{Scope.} We check Eq.~\eqref{eq:rank} at observed counts (Appendix~\ref{app:derivations}). At \(c=.90\), fewer than 36 calibration tails trigger a pooled cutoff targeting overall coverage. Theorem~1 covers neither this fallback nor serial dependence.
\nonfrenchspacing

%% file: related.tex
\section{Related Work}\label{sec:related}
\frenchspacing
\textbf{Which trajectories are covered?}
CopulaCPTS models dependence across forecast steps \citep{sun2024}. MultiDimSPCI uses ellipsoids to capture dependence across variables \citep{xu2024}. High coverage over all paths can still leave most large errors uncovered. Group-conditional conformal prediction allows groups to depend on the candidate outcome \citep{vovk2012}. We separate ordinary and tail errors and apply each cutoff only on its side of the boundary.

\textbf{Where should the region expand?}
Normalized conformal prediction adjusts size to forecast difficulty \citep{papadopoulos2008normalized,lei2018}. The normalized local ellipsoid (NLE) estimates shape from nearby inputs \citep{messoudi2022}. Minimum-volume conformal sets (MVCS) optimize volume directly \citep{braunJASA}. For a given input, NLE uses one covariance for all candidate paths. TAG can use different shapes for ordinary and tail errors.

\citet{zhang2026tailgeometry} learns a metric under a conditional value-at-risk constraint and calibrates marginally. TAG defines the tail from raw errors before learning its shape. The tail has its own coverage requirement and cutoff. Only the part outside the boundary contributes to tail volume.

\textbf{Which volume should guide selection?}
Selecting among conformal sets can improve efficiency \citep{yang2025select}. The volume ordering can change from nominal to deployment ranks \citep{wu2026matched}. We find a reversal even at the same rank. A smaller ellipsoid can leave more volume outside the boundary. Equation~\eqref{eq:certificate} can certify this reversal without numerical integration. TAG compares clipped volumes at the expected deployment ranks.
\par\nonfrenchspacing

%% file: experiments.tex
\providecommand{\assetpath}{}
\input{\assetpath numbers.tex}
\makeatletter\let\tagrows\@@input\makeatother
\newcommand{\tagmiss}[1]{\textcolor[gray]{0.60}{#1}}
\section{Experiments}\label{sec:tag-results}
\input{experiment_tables/table1}

\frenchspacing
\textbf{How much space does it take to meet both coverage targets?}
We compare TAG with three external methods under the same calibration rule (\S\ref{sec:external}). We then separate the effects of scale and tail shape (\S\ref{sec:components}) and ask how moving up one rank can reverse a saving (\S\ref{sec:reversal}). Across coverage targets, can reshaping still save space when TAG and TAG-Fixed cover exactly the same test paths (\S\ref{sec:sweep})?

\textbf{Experimental Setup.}
We forecast five steps on ten datasets. External comparisons use two simulators with frozen recurrent predictors and four observational datasets with ridge predictors. Ablations add Solar, ECL, ETTm1 and Weather. Methods share forecasts, thresholds, paths and calibration budgets. Selection uses only training data. By default \(c=.90\) and \(\delta=.05\), with the fallback in \S\ref{sec:guarantees}.

\textbf{Evaluation Metrics.}
We measure whole-path coverage overall and among tail paths. To qualify, both unrounded lower bounds must reach \(c\). We use the 2.5th percentiles of 2,000 block bootstrap estimates (Appendix~\ref{app:protocol}). These checks differ from Theorem~1's guarantee. We show volumes and savings in light gray if either check fails. We average volumes over test inputs and fits before taking ratios. Each observational dataset has one fit. Each simulator has five fits on the same 15,000 test paths.
\par\nonfrenchspacing

\subsection{Main Results at 90\% Coverage}
\label{sec:external}
\frenchspacing
All methods use the same PAC ranks and separate group cutoffs when feasible. We compare TAG with CopulaCPTS, MVCS and NLE. We use TAG-Fixed, with a shared shape and constant scale, to assess the benefit of adapting both.

At 90\%, TAG passes both checks on five of six datasets. No method qualifies on NOAA GDP. \textbf{TAG yields smaller regions than the best qualifying external method on four datasets and than TAG-Fixed on four.} TAG ranks first in Table~\ref{tab:external} on Particle, CAMELS-US and PeMS-BAY, saving about 18\%, 60\% and 60\% over the best external methods.

On Drone, TAG saves 97\% over MVCS but uses 2.75 times the volume of TAG-Fixed. On Argoverse, TAG saves 41\% over TAG-Fixed, yet NLE gives the smallest region.
\par\nonfrenchspacing

\subsection{Ablation Study of Scale and Tail Geometry}
\label{sec:components}
\frenchspacing
\textbf{What does tail geometry add at a fixed scale?}
Starting from TAG-Fixed, we apply TAG's selected scale to both groups while retaining their shared shape (Table~\ref{tab:attribution}A). We then change only the tail shape. We recalibrate each variant on the same paths. In this last step, the ordinary region stays fixed. Only the tail shape and its calibrated cutoff can affect volume (Eq.~\eqref{eq:whole-saving}). On PeMS-BAY, scale saves 47.54\% of the original volume and geometry saves 5.32\% of what remains, for a total saving of 50.33\%.

TAG selects unit scale on both Argoverse and Drone. Reshaping the tail reduces volume by \evargoverseBC{} on Argoverse but increases it by 174.78\% on Drone. On Argoverse, both methods qualify. TAG covers 65 of 67 tail paths and \mbox{TAG-Fixed} covers 66. Section~\ref{sec:sweep} examines targets where both cover exactly the same paths.

\nonfrenchspacing
\input{experiment_tables/table2}
\frenchspacing
\textbf{How does scale affect the benefit of changing shape?}
CAMELS-US and PeMS-BAY show the largest savings over TAG-Fixed. Table~\ref{tab:attribution}B compares shared and learned tail shapes at unit scale (\(\tau=0\)) and at TAG's selected scale \mbox{(\(\tau=.25\))}. We refit the matrices and recalibrate without repeating selection. All eight combinations qualify. We set the volume of TAG-Fixed to 100. The interaction measures how much more or less geometry saves after scale adaptation.

On PeMS-BAY, geometry saves 5.96 points at unit scale and 2.79 points after scale adaptation. The interaction is negative (\(-3.17\) points), yet combining both gives the smallest region. On CAMELS-US, scale adaptation reduces the cost of changing shape from 3.35 to 0.61 points. The interaction is positive (\(+2.74\) points), yet scale alone gives the smallest~region.

We average each component's savings over the two orders. Scale contributes most of the savings on CAMELS-US and PeMS-BAY (53.06 and 45.96 points). Geometry contributes \(-1.98\) and \(+4.37\) points, respectively. Even with matrices fixed at their unit-scale values, scale alone saves about half the volume on both datasets.

\textbf{What if each method selects its own scale?}
Tuned normalized CP (NCP) searches the same scales with a shared shape (\(\lambda=1\)). On PeMS-BAY, the 89.5\% training threshold for tail coverage rules out \(\tau=.25\) and .50 for NCP. NCP selects~.75 and TAG selects .25. TAG saves 57.99\% over independently tuned NCP. At the same scale (\(\tau=.25\)), the saving attributable to tail geometry is 5.32\%. When we remove the screen and repeat selection, TAG's volume exceeds NCP's by 5.23\%.
\par\nonfrenchspacing

\subsection{Volume Analysis and Rank Reversals}
\label{sec:reversal}
\frenchspacing
At unit scale, reshaping saves space on Argoverse but costs space on Drone (Table~\ref{tab:attribution}A). \textbf{Can the same shape save space at one rank and cost more at the next?} Since TAG and \mbox{TAG-Fixed} share the ordinary region, we compare exterior volumes (Eq.~\eqref{eq:whole-saving}). Their ratio is the full volume ratio (\(F\)) times the ratio of retained fractions (Clip).
\par\begingroup\centering
\footnotesize
\setlength{\tabcolsep}{1pt}
\begin{tabular*}{\linewidth}{@{\extracolsep{\fill}}lrrrrrr@{}}
\toprule
 & & & & & \multicolumn{2}{c}{Saving (\%)}\\
\cmidrule(lr){6-7}
 Target & \(k_B\) & \(F\) & Clip & Exterior & Bound & Est.\\ \midrule
 Argo. 94\% & 130 & .224 & 1.038 & .233 & \(\ge 66.24\) & \(76.74\)\\
 \midrule
 Drone 83\% & 39 & \(<.001\) & 3.186 & \(<.001\) & \(\mathbf{\ge 6.63}\) & \(32.76\)\\
 Drone 84\% & 40 & .513 & 13.008 & 6.679 & \(\mathbf{\le -77.58}\) & \(-305.33\)\\
 Drone 90\% & 41 & .936 & 5.859 & 5.481 & \(\le -65.83\) & \(-367.44\)\\
\bottomrule
\end{tabular*}
\par
\emph{Bound} is analytic. \emph{Est.} is numerical. Negative values mean growth.
\par\endgroup
The third Drone fit selects the same shape at 83\% and 84\%. Its long axis follows the dominant direction of training tails. The paths TAG ranks 39th and 40th differ by just 4.10\% in whitened norm, yet their energy shares along this axis are 82\% and 19\%. The second path extends farther along the short axes. To cover it, TAG expands all 15 axes as its cutoff rises from 3.31 to 6.88. TAG-Fixed ranks the same 41 paths separately. Its cutoff rises only from 6.13 to 6.36. At rank~40, TAG nearly halves the full volume yet leaves an estimated 6.68 times as much outside the boundary.

\textbf{No numerical integration is needed to prove the reversal.} At rank 39, TAG's upper bound on exterior volume is below the lower bound for TAG-Fixed. At rank 40, TAG's lower bound exceeds the upper bound for TAG-Fixed (Corollary~1). Total volume falls by at least 6.63\% and rises by at least 77.58\%, respectively (Appendix~\ref{app:derivations}, Eq.~\eqref{eq:quant}). Both methods qualify at all 18 targets using this shape. We certify savings through rank 39 and increases thereafter.

At 90\%, only fit 3 changes shape. Its 13.06\% OOF saving becomes a 367.44\% increase. Its baseline volume share rises from 1.71\% to 47.57\%. Mean volume across five fits falls 0.22\% OOF but rises 174.78\% at deployment.

On Argoverse at 94\%, the lower cutoff outweighs the larger shape factor. How often does reshaping save space?
\par\nonfrenchspacing

\begin{figure*}[!t]
\centering
\includegraphics[width=\textwidth]{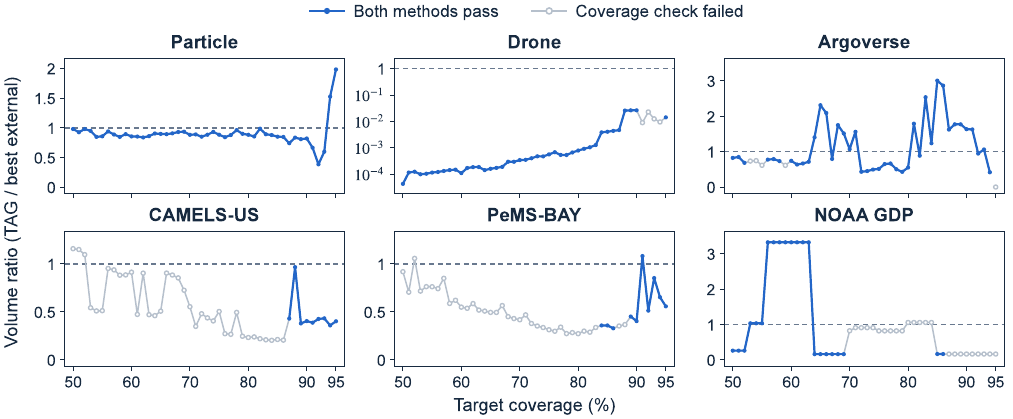}
\caption{\textbf{Five-step prediction volume relative to the best qualifying external baseline.}
At each target, we divide TAG's mean volume by the smallest mean volume among CopulaCPTS, MVCS and NLE passing both coverage checks. Blue points mark eligible comparisons. Values below one favor TAG. Of the 106 gray points, only TAG qualifies at 6, only external methods at 28 and neither at 72. Without a qualifying baseline, we show the smallest external volume as reference only. Drone uses a logarithmic vertical axis.}
\label{fig:external-sweep}
\end{figure*}

\subsection{Sensitivity Analysis Across Coverage Targets}
\label{sec:sweep}
We first compare TAG with external baselines, then isolate the effect of shape on Argoverse.
We test 46 coverage targets from 50\% to 95\% on six datasets. At each target, TAG reselects shape and scale. External methods keep their shapes, and all methods recalibrate (Appendix~\ref{app:protocol}).

In Figure~\ref{fig:external-sweep}, blue points below one favor TAG over the best qualifying external baseline. \textbf{TAG wins 138 of 170 eligible comparisons.} At 90--95\%, it wins 19 of 25, including 6/6 on CAMELS-US and 2/5 on Argoverse. On Drone, TAG beats MVCS at all 42 eligible targets, even at 90\%, where it trails TAG-Fixed.

\textbf{How much space can reshaping affect?}
Only 67 of 11,922 Argoverse test paths (0.56\%) fall in the tail. \textbf{Yet at all 46 targets, over 99.99\% of TAG-Fixed's volume lies outside the ordinary-error boundary.} Any one of the five forecast steps proves this bound for the entire region without using test hits (Proposition~2, Appendix~\ref{app:derivations}).

\input{experiment_tables/table3}

\textbf{How much does reshaping save?}
TAG changes only tail shape at 35 targets. Volume falls at 34. Step five alone certifies savings at 17. TAG and TAG-Fixed both qualify at 30 of the 35. \textbf{TAG saves 30.74--82.60\% over TAG-Fixed at all 30} and beats NLE at 23 (Table~\ref{tab:argo-sensitivity}). TAG covers fewer tails than TAG-Fixed at 23 of the 30.

TAG and TAG-Fixed pass the block check at 41 of 46 targets. They cover exactly the same paths at 16 of the 41. At ten, TAG keeps the shared shape and ties in volume. At the other six, reshaping alone saves \textbf{35.35--76.74\%} (Table~\ref{tab:argo-matched}).
At 80\%, both cover 10,233 paths including 65 tails. TAG saves 76.69\% over TAG-Fixed and 44.88\% over NLE.

\textbf{Sensitivity to coverage checks.}
All three methods pass all four checks at 80\%, 88\% and 91\%.
At 91--95\%, TAG and TAG-Fixed match path for path, covering 66 of 67 tails. Tails occur in 53 of 1,405 scene groups. Scene resampling raises the tail lower bound from 94.91\% to 95.16\%, admitting 95\%, where TAG uses 5.21\% more volume than TAG-Fixed.
Assuming independent paths, the exact 95\% binomial lower bound is 93.11\%. TAG still wins 30/30 as 53\% replaces 94\%. At 97.5\% confidence, only 91\% passes in the 91--95\% range (Table~\ref{tab:argo-sensitivity}).

%% file: numbers.tex
\newcommand{\evallPass}{6/10}
\newcommand{\evqualifiedPass}{6/7}
\newcommand{\evtailMin}{36}
\newcommand{\evnoaaTail}{10}
\newcommand{\evnoaaLB}{86.27\%}
\newcommand{\evparticleExternalSaving}{17.96\%}
\newcommand{\evparticleExternal}{0.820}
\newcommand{\evparticleFixed}{0.929}
\newcommand{\evdroneExternalSaving}{97.35\%}
\newcommand{\evdroneExternal}{0.027}
\newcommand{\evdroneFixed}{2.748}
\newcommand{\evargoverseExternalSaving}{-63.69\%}
\newcommand{\evargoverseExternal}{1.637}
\newcommand{\evargoverseFixed}{0.592}
\newcommand{\evcamelsExternalSaving}{59.54\%}
\newcommand{\evcamelsExternal}{0.405}
\newcommand{\evcamelsFixed}{0.489}
\newcommand{\evpemsExternalSaving}{59.57\%}
\newcommand{\evpemsExternal}{0.404}
\newcommand{\evpemsFixed}{0.497}
\newcommand{\evexternalWins}{4/5}
\newcommand{\evoverallWins}{3/5}
\newcommand{\evargoverseAB}{19.18\%}
\newcommand{\evargoverseBC}{40.76\%}
\newcommand{\evargoverseCD}{0.00\%}
\newcommand{\evcamelsAB}{0.18\%}
\newcommand{\evcamelsBC}{3.35\%}
\newcommand{\evcamelsCD}{52.67\%}
\newcommand{\evpemsAB}{19.69\%}
\newcommand{\evpemsBC}{5.96\%}
\newcommand{\evpemsCD}{47.19\%}
\newcommand{\evsolarAB}{39.50\%}
\newcommand{\evsolarBC}{0.00\%}
\newcommand{\evsolarCD}{17.15\%}
\newcommand{\evparticleBasePass}{5/5}
\newcommand{\evparticleBaseChange}{0.00\%}
\newcommand{\evparticleNomPass}{5/5}
\newcommand{\evparticleNomChange}{8.28\%}
\newcommand{\evparticleFullPass}{5/5}
\newcommand{\evparticleFullChange}{25.16\%}
\newcommand{\evdroneBasePass}{4/5}
\newcommand{\evdroneBaseChange}{0.00\%}
\newcommand{\evdroneNomPass}{4/5}
\newcommand{\evdroneNomChange}{20.54\%}
\newcommand{\evdroneFullPass}{5/5}
\newcommand{\evdroneFullChange}{20.71\%}
\newcommand{\evnomRankRatio}{0.58}
\newcommand{\evpacRankRatio}{1.65}
\newcommand{\evcrossTarget}{92.86\%}
\newcommand{\evrankBulk}{2819}
\newcommand{\evrankTail}{41}
\newcommand{\evdeployRatio}{6,567}
\newcommand{\evdevelopmentSwitch}{12/18}
\newcommand{\evfreshSwitch}{5/10}
\newcommand{\evdrOther}{4.67}
\newcommand{\evparticleSweepPass}{46/46}
\newcommand{\evparticleSweepLowSave}{2/30}
\newcommand{\evparticleSweepHighSave}{13/16}
\newcommand{\evpemsSweepPass}{16/46}
\newcommand{\evpemsFixedPass}{11/46}
\newcommand{\evpemsLow}{0.497}
\newcommand{\evpemsHigh}{1.330}
\newcommand{\eveclTail}{58}
\newcommand{\evcalRate}{1.47\%}
\newcommand{\evtestRate}{3.12\%}
\newcommand{\evpeakFactor}{1.80}
\newcommand{\eveclLB}{51.46\%}
\newcommand{\evettHits}{0/10}
\newcommand{\evweatherHits}{0/3}
\newcommand{\evstaticPass}{5/10}
\newcommand{\evintervalCount}{6}
\newcommand{\evlongTen}{1.00}
\newcommand{\evnomTen}{0.9606}
\newcommand{\evlongFifteen}{1.00}
\newcommand{\evnomFifteen}{0.8152}

%% file: experiment_tables/table1.tex
\begin{table*}[!t]
\centering
\caption{Five-step prediction regions under the same PAC calibration policy at 90\% joint and tail coverage.}
\label{tab:external}
\footnotesize
\setlength{\tabcolsep}{1.15pt}
\renewcommand{\arraystretch}{1.12}
\begin{tabular*}{\linewidth}{@{\extracolsep{\fill}}l@{\hskip 6pt}rrr@{\hskip 6pt}rrr@{\hskip 6pt}rrr@{\hskip 6pt}rrr@{\hskip 6pt}rrr@{\hskip 6pt}r@{}}
\toprule
 & \multicolumn{9}{c}{External scores} & \multicolumn{6}{c}{Shared and adaptive geometry} & \\
\cmidrule(lr){2-10}\cmidrule(lr){11-16}
 & \multicolumn{3}{c}{CopulaCPTS} & \multicolumn{3}{c}{MVCS} & \multicolumn{3}{c}{NLE} &
 \multicolumn{3}{c}{TAG-Fixed} & \multicolumn{3}{c}{\textbf{TAG}} & Saving \\
\cmidrule(lr){2-4}\cmidrule(lr){5-7}\cmidrule(lr){8-10}\cmidrule(lr){11-13}\cmidrule(lr){14-16}
Domain & All & Tail & \(R\!\downarrow\) & All & Tail & \(R\!\downarrow\) & All & Tail & \(R\!\downarrow\) & All & Tail & \(R\!\downarrow\) & All & Tail & \(R\!\downarrow\) & vs.\ ext.\ (\%) \\
\midrule
\tagrows experiment_tables/external_rows.tex
\bottomrule
\end{tabular*}
\par\smallskip\begin{minipage}{\linewidth}\footnotesize
All and Tail are overall and tail coverage lower bounds (\%). \(R\) is mean volume relative to TAG-Fixed. \textbf{Bold} and \underline{underlined} entries rank first and second among qualifying methods. Saving compares TAG with the tightest qualifying external score. \tagmiss{Gray} marks failed checks and associated comparisons. On NOAA GDP none qualify, so we use the smallest external volume (MVCS) for display only.
\end{minipage}
\end{table*}

%% file: experiment_tables/table2.tex
\begin{table*}[!t]
\centering
\caption{Separating origin scale from tail geometry. Positive savings indicate smaller regions.}
\label{tab:attribution}
\footnotesize
\setlength{\tabcolsep}{1.95pt}
\renewcommand{\arraystretch}{1.12}
\resizebox{\linewidth}{!}{\begin{tabular}{@{}lr@{\hskip 6pt}rr@{\hskip 6pt}rrr@{\hskip 6pt}rrr@{\hskip 6pt}rrr@{\hskip 6pt}rrrr@{}}
\toprule
\multicolumn{17}{@{}l}{\textbf{A\quad Matched scale across ten domains} \quad Coverage lower bounds (\%), relative volume \(R\) and savings (\%)}\\
\addlinespace[2pt]
 & & \multicolumn{2}{c}{TAG-Fixed} & \multicolumn{3}{c}{Shared at \(\hat\tau\)} & \multicolumn{3}{c}{\textbf{TAG} at \(\hat\tau\)} & \multicolumn{3}{c}{Tuned NCP} & \multicolumn{4}{c}{Volume saved \(\uparrow\)}\\
\cmidrule(lr){3-4}\cmidrule(lr){5-7}\cmidrule(lr){8-10}\cmidrule(lr){11-13}\cmidrule(l){14-17}
Domain & Tails & All & Tail & All & Tail & \(R\!\downarrow\) & All & Tail & \(R\!\downarrow\) & All & Tail & \(R\!\downarrow\) & Scale & \textbf{Geom.} & Total & vs.\ NCP \\
\midrule
\tagrows experiment_tables/matched_rows.tex
\bottomrule
\end{tabular}}
\par\smallskip\begin{minipage}{\linewidth}\footnotesize
Tail counts use distinct test paths. All, Tail and \(R\) follow Table~\ref{tab:external}. Scale compares Shared at TAG's chosen \(\hat\tau\) with TAG-Fixed. \textbf{Geom.} compares TAG with Shared at that same scale. Total compares TAG with TAG-Fixed. Tuned normalized CP (NCP) selects its own scale with shared geometry. The last column compares TAG with NCP. \tagmiss{Gray} marks failed checks and the associated savings.
\end{minipage}
\par\medskip\footnotesize
\begin{tabular*}{\linewidth}{@{\extracolsep{\fill}}l*{12}{r}@{}}
\toprule
\multicolumn{13}{@{}l}{\textbf{B\quad Crossed geometry and scale ablation} \quad All four settings pass both coverage checks in each domain}\\
\addlinespace[2pt]
& \multicolumn{2}{c}{Settings} & \multicolumn{4}{c}{Volume index \(\downarrow\)} & \multicolumn{4}{c}{Savings in baseline points} & \multicolumn{2}{c}{Frozen matrices (\%)}\\
\cmidrule(lr){2-3}\cmidrule(lr){4-7}\cmidrule(lr){8-11}\cmidrule(l){12-13}
Domain & \(\hat\lambda\) & \(\hat\tau\) & Fixed & Geom. & Scale & Both & Geom. & Scale & Total & Interact. & Scale & Geom. \\
\midrule
\tagrows experiment_tables/factorial_rows.tex
\bottomrule
\end{tabular*}
\par\smallskip\begin{minipage}{\linewidth}\footnotesize
Each row sets TAG-Fixed to 100. \textbf{Bold} marks the smallest index. Averaging each component's marginal saving over the two orders splits the interaction equally, so the two contributions sum to Total. Interaction reports the departure from additive savings. The final pair repeats the Scale and Geom. comparisons in A with the matrices learned at \(\tau=0\) held fixed.
\end{minipage}
\end{table*}

%% file: experiment_tables/table3.tex
\begin{table}[!t]
\centering
\caption{\textbf{Argoverse under four coverage checks.} We report wins/eligible pairs for 35 shape changes at unit scale. The first two ratios compare TAG with TAG-Fixed on all eligible pairs and on those covering identical paths. NLE qualifies at every such target. \emph{Limit} gives the tail coverage lower bound at 94\%.}
\label{tab:argo-sensitivity}
\footnotesize
\setlength{\tabcolsep}{1pt}
\renewcommand{\arraystretch}{1.08}
\begin{tabular*}{\linewidth}{@{\extracolsep{\fill}}lrrrr@{}}
\toprule
Check & vs.\ Fixed & Same hits & vs.\ NLE & Limit (\%)\\
\midrule
Blocks & \textbf{30/30} & 6/6 & 23/30 & 94.91\\
Scenes & \textbf{30/31} & 6/7 & 23/31 & 95.16\\
Exact 95\% & 30/30 & 5/5 & 23/30 & \tagmiss{93.11}\\
Exact 97.5\% & 24/24 & 3/3 & 19/24 & \tagmiss{91.96}\\
\bottomrule
\end{tabular*}
\end{table}

%% file: discussion.tex
\section{Discussion and Conclusion}\label{sec:discussion}
Few paths cross the large-error boundary, yet most prediction volume can lie beyond it. At the same rank, a smaller ellipsoid can leave more volume outside. On one Drone fit, our bounds prove that the same shape saves space at one rank and costs more at the next. TAG therefore estimates volume after clipping at the expected rank. On Argoverse, reshaping alone saved space while meeting both targets and covering the same paths as TAG-Fixed. Scale contributed most on CAMELS-US and PeMS-BAY. The pooled fallback targets overall coverage only. Tail coverage under shift remains open for TAG \citep{barber2023}.

%% file: statements.tex
\section*{Impact Statement}
Two prediction regions can cover the same fraction of inflow paths yet miss different ones. An operator who uses one of these regions to assess a reservoir release plan could overlook several days of unexpectedly high inflow. Tail coverage tells us how often a region includes the true path when the forecast is far off.

A well-predicted flood can fall outside the error tail, so high tail coverage does not guarantee high coverage during floods. Our experiments measure coverage and volume. We did not test whether smaller regions improve release decisions or reduce harm. We recommend checking coverage during high inflows separately and monitoring changes in the distribution of forecast errors. If too few tail paths are available for calibration, users should be told that TAG targets only overall coverage.

%% file: experiment_tables/supplement.tex
\section{Geometry and calibration}\label{app:derivations}

\paragraph{Uniform rescaling.}
Multiplying the final shape matrix \(G\) by a positive constant divides every tail score by the square root of that constant.
At a fixed rank, the cutoff scales in the same way, leaving the calibrated ellipsoid unchanged.

\paragraph{Proof of Proposition 2.}
For \(Z\) uniform on the unit ball, \(AZ\) is uniform on \(K\) by the constant nonzero Jacobian determinant.
Thus \(\rho=\Pr\{\exists h:\|A_hZ\|_2\ge b_h\}\), with probability over \(Z\) alone.
Fix \(h\) and let \(P_j\) project onto the first \(j\) right singular vectors of \(A_h/b_h\).
Write \(R_j=\|P_jZ\|_2\).
Slicing the ball at squared projected radius \(t\) gives a density proportional to \(t^{j/2-1}(1-t)^{(d-j)/2}\) on \((0,1)\).
Hence \(R_j^2\sim\mathrm{Beta}(j/2,1+(d-j)/2)\).
We have \(\sigma_{hj}R_j\le\|A_hZ\|_2/b_h\le\sigma_{h1}R_m\).
If the left side reaches one, step \(h\) crosses its threshold. A crossing requires the right side to reach one.
Take the maximum lower bound over \(h,j\) and use the union bound over steps to obtain Eq.~\eqref{eq:share} without independence.

\paragraph{A sharper upper bound.}
Write \(P_mZ=R_m W\) in singular coordinates.
By rotational symmetry, \(W\) is uniform on the unit sphere in \(\mathbb R^m\) and independent of \(R_m\).
Given \(W\), the crossing probability is \(H_m(\sum_j W_j^2\sigma_{hj}^2)\).
\(H_m\) vanishes on \((0,1]\).
For \(x>1\), differentiating the beta tail gives
\[
 H'_m(x)\propto x^{-1-m/2}(1-1/x)^{(d-m)/2},\qquad
 \frac{H''_m(x)}{H'_m(x)}=\frac{d+2-(m+2)x}{2x(x-1)}.
\]
For \(d>m\), the right derivative at one is zero, so \(H_m\) is convex on \((0,(d+2)/(m+2)]\).
For \(d=m\), this interval ends at one.
If \(\sigma_{h1}^2\le(d+2)/(m+2)\), Jensen's inequality with weights \(W_j^2\) bounds the conditional probability above by \(\sum_j W_j^2 H_m(\sigma_{hj}^2)\).
Averaging over \(W\) gives \(\sum_j H_m(\sigma_{hj}^2)/m\) since \(\mathbb E[W_j^2]=1/m\). \(\square\)

\paragraph{Proof of Corollary 1.}
The ordinary volume \(V_A\) cancels.
In units of the mean full shared volume, the exterior volumes are \(\rho_I\) and \(F\rho_G\).
Disjoint bounds give Eq.~\eqref{eq:certificate} even when \(\rho_I=0\).
At unit scale, take \(U_A>0\) with \(V_A/|K_I|\le U_A\).
For the ideal shared map the full ordinary ellipsoid gives \(U_A=(q_0/q_I)^d\).
For \(V(I)>0\), direct subtraction gives
\[
 \Delta_V=1-\frac{V(G)}{V(I)}=\frac{\rho_I-F\rho_G}{V_A/|K_I|+\rho_I},\qquad
 \frac{V_B(I)}{V(I)}\ge\frac{\ell_I}{U_A+\ell_I}.
\]
Replacing \(V_A/|K_I|\) by \(U_A\) cannot increase \(|\Delta_V|\).
The signed ratio then increases with \(\rho_I\) and decreases with \(\rho_G\).
For savings, use the smallest shared exterior and the largest TAG exterior.
For increases, reverse the choices.
\begin{equation}
 \ell_I>F U_G\ \Longrightarrow\ \Delta_V\ge\frac{\ell_I-F U_G}{U_A+\ell_I},
 \qquad
 F\ell_G>U_I\ \Longrightarrow\ -\Delta_V\ge\frac{F\ell_G-U_I}{U_A+U_I}.
 \label{eq:quant}
\end{equation}

\paragraph{Projection bounds on Drone.}
With \(d=15\) and \(m=3\), we use \(j=1\) for the lower bound and \(j=3\) for the upper bound.
In both cases the second beta parameter is an integer.
For \(\sigma>1\), the beta tail reduces to a finite sum
\[
 H_j(\sigma^2)=1-\sigma^{-j}\sum_{r=0}^{(15-j)/2}\frac{(j/2)_r}{r!}(1-\sigma^{-2})^r.
\]
Here \((z)_0=1\) and \((z)_r=z(z+1)\cdots(z+r-1)\).
Differentiating in \(\sigma^{-2}\) gives the negative beta density, and both sides vanish at \(\sigma=1\).
A floating-point SVD suggests endpoints \(t\) on a \(10^{-4}\) grid.
The singular values above \(t\) correspond to positive eigenvalues of \(A_hA_h^\top/b_h^2-t^2I\).
All roots are real, so sign changes in the characteristic polynomial count positive roots exactly (omit zero coefficients).
We verify the endpoints and evaluate the sum in rational arithmetic.

\paragraph{Precision of the fitted maps.}
For Drone fit 3, we compared the ordinary, shared and TAG factors from raw residuals with reconstructions that undo the archived ridge and shrinkage before applying the selected settings.
Exact arithmetic on each pair of binary64 factors gives \(\|B^{-1}\widetilde B-I\|_F<5\times10^{-11}\).
Relative cutoff errors are below \(1.4\times10^{-11}\), with identical step thresholds.
For \(A=qB\) and \(\widetilde A=\widetilde q\widetilde B\), the product bound gives
\[
 \|A^{-1}\widetilde A-I\|_2\le(1+5\times10^{-11})(1+1.4\times10^{-11})-1<10^{-8}=\epsilon.
\]
With \(t_\pm=1\pm\epsilon\), the singular values of \(A^{-1}\widetilde A\) lie in \([t_-,t_+]\), so \(t_-K\subseteq\widetilde K\subseteq t_+K\).
Intersecting with the same exterior preserves inclusion.
Applying Proposition~2 to the scaled ellipsoids gives
\[
 t_-^d\ell(t_-K)\le\frac{|\widetilde K\cap D_x^c|}{|K|}\le t_+^d U(t_+K).
\]
The upper bound can exceed one because the denominator is the original full volume.
Apply these bounds to \(K_I,K_G\) with \(F=|\det A_G|/|\det A_I|\).
For the common ordinary part with original map \(A_0\), take \(U_A=t_+^d|\det A_0|/|\det A_I|\) in Eq.~\eqref{eq:quant}.
Across all eight ranks the enlarged shared ellipsoid has \(\sigma_{h1}^2<3.125<17/5\), allowing the sharper bound at every step.

\paragraph{Checking both signs.}
On Drone fit 3, 18 targets use \(\eta=\mathrm{id},\lambda=.6,\tau=0\) and the same 41 calibration tails.
At rank 39, the upper bound on the full TAG tail volume is below the lower bound on the shared exterior.
At rank 40, one projection places the lower bound on the TAG exterior above the upper bound on the shared exterior.
Equation~\eqref{eq:quant} gives the following guarantees from outward-rounded inputs.
\begin{center}
\small
\begin{tabular}{@{}crrrrr@{}}
\toprule
Target & Rank & Ordinary upper \(U_A\) & Shared exterior & TAG exterior & Saving \(\Delta_V\)\\
\midrule
83\% & 39 & .04832283 & \(\ell_I\ge.00344905\) & \(F U_G\le.000015161\) & \(\ge 6.63\%\)\\
84\% & 40 & .03209133 & \(U_I\le.09800164\) & \(F\ell_G\ge.1989296\) & \(\le-77.58\%\)\\
\bottomrule
\end{tabular}
\end{center}
The TAG cutoff paths at ranks 39 and 40 have shared scores of 6.106 and 6.357, placing them 38th and 40th under the shared score.
Ranks \(28,33,34,35,36,39\) yield savings, while ranks \(40,41\) yield increases.
These certificates require neither test outcomes nor numerical integration.

\paragraph{A single-step bound on Argoverse.}
With \(d=10\) and \(j=m=2\), \(H_2(x)=[1-1/x]_+^5\).
At unit scale, use a single step to lower-bound \(\rho_I\) and set \(U_G=1\) in Eq.~\eqref{eq:quant}.
Whenever \(\ell_I>F\), this gives \(\Delta_V\ge(\ell_I-F)/(U_A+\ell_I)\).

\paragraph{Five separate bounds on the same 46 Argoverse regions.}
For each two-row block \(L_h\), we bound its smaller singular value from below and its threshold from above. The respective bounds are \(\underline\sigma=(.861,1.716,2.757,3.975,5.340)\) and \(b^+=(6.017,11.718,17.942,24.363,31.145)\).
Rational arithmetic on the stored entries verifies \(L_hL_h^\top-\underline\sigma_h^2 I\succ0\) and \(b_h\le b_h^+\).
Thus \(\sigma_{h2}\ge q_I\underline\sigma_h/b_h^+\) in Eq.~\eqref{eq:share}.
Round \(q_I\) down and \(q_0\) up to three decimals.
We omit the shared radius multiplier \(\sqrt{1+10^{-12}}\) conservatively and retain the candidate ridge in the determinant ratio for \(F\).
Each step alone gives \(V_B(I)/V(I)>99.999\%\) at all 46 targets.

Of 35 shape-only targets, the five steps separately certify savings at 11, 12, 14, 15 and 17.
Both methods pass the block check at all 17 certified by step 5.
At 94\%, step 5 gives \(\ell_I>0.66423\) using \(q_I>20.808\).
With \(q_0<5.946\) and the fitted maps, \(U_A<3.64\times10^{-6}\) and \(F<0.22423\).
Equation~\eqref{eq:quant} with \(U_G=1\) therefore guarantees a saving of more than 66.24\%.
The volume bounds use neither test hits nor volume estimates. Coverage is checked separately.

\paragraph{Holding geometry fixed.}
The fitted tail factors at 80\%, 92\%, 93\% and 95\% are identical entry by entry.
With a common determinant factor of 1.453, ranks 115, 128, 129 and 131 give \(F=0.216,0.426,0.437,0.9996\), respectively.
The estimated issued volume falls by 76.69\% at 80\%.
At 95\% it rises by \tagmiss{5.21\%} despite \(F<1\). The pair passes the scene check but fails the block check there.
The ordinary rank varies across targets, but the ordinary part cancels within each comparison.

\paragraph{Finite-sample calibration ranks.}
By Eq.~\eqref{eq:rank}, the maximum first qualifies at \(n_{\min}=\lceil\log(\delta_g)/\log c\rceil\).
At \(c=.90\) this requires 36 scores per group for \(\delta_g=.025\), or 29 pooled scores for \(\delta=.05\).
For \(n_g\ge n_{\min}\), compute the smallest admissible rank \(k\) at \(n_{\mathrm{eff}}=\lfloor n_g/w\rfloor\).
Use rank \(\lceil n_g k/n_{\mathrm{eff}}\rceil\) among the observed scores and check Eq.~\eqref{eq:rank} at \(n_g\).
We use \(w=1\) for tails, \(\min(20,n_g/n_{\min})\) for ordinary errors and \(\min(20,\lfloor n_g/n_{\min}\rfloor)\) globally.
With too few tails, we pool all \(s_0\) scores (\(\delta=.05\)). Equation~\eqref{eq:rank} alone does not guarantee coverage conditional on this switch. If no finite rank qualifies, the cutoff is \(+\infty\).
All 53 ranks in Table~\ref{tab:rankpaired} and all 1,243 TAG ranks in Figure~\ref{fig:external-sweep} satisfy Eq.~\eqref{eq:rank} at the observed counts.
In the sweep, the 599 tail ranks are minimal. The 599 ordinary and 45 global ranks exceed their minima.

\paragraph{Grouping at fixed shape.}
In the nominal CAMELS-US diagnostic, both rules cover 67,500 of 75,234 paths.
Of the 2,125 tail paths, the global cutoff covers none and the group cutoffs cover 1,980.
With a shared shape and \(q_B\ge q_0\), grouping removes only the band in Section~\ref{sec:issued} relative to using \(q_B\) everywhere.
This reduces volume by 19.18\% on Argoverse, 0.18\% on CAMELS-US, 19.69\% on PeMS-BAY and 39.50\% on Solar.

\paragraph{Tail reference.}
For each step \(h\), Solar and ECL use the linearly interpolated 99th percentile of \(\|r_h\|_2\) on the predictor's training paths.
Elsewhere we sort these norms on \(n_{\rm ref}\) separate reference paths and take ascending rank \(\lfloor.99(n_{\rm ref}+1)\rfloor\).
Ties enter the tail. All methods and targets share the thresholds.

\clearpage
\section{Experimental protocol}\label{app:protocol}

\begin{table}[!ht]
\centering
\caption{\textbf{Five-step paths and tail counts at the 90\% target.} \(d\) is the full five-step residual dimension. Counts are per fit. Ranges span the five fits sharing a simulator test set. The last column gives the calibration rule for Tables~\ref{tab:external} and~\ref{tab:attribution}.}
\label{tab:splits}
\footnotesize
\begin{tabular*}{\linewidth}{@{\extracolsep{\fill}}llrrrrrrrrl@{}}
\toprule
& & & & \multicolumn{2}{c}{Shape training} & \multicolumn{2}{c}{Calibration} & \multicolumn{2}{c}{Test} & \\
\cmidrule(lr){5-6}\cmidrule(lr){7-8}\cmidrule(lr){9-10}
Dataset & Target (step) & \(d\) & Fits & Paths & Tails & Paths & Tails & Paths & Tails & Rule \\
\midrule
Particle & Position (sim.) & 10 & 5 & 2,000 & 61--81 & 3,000 & 104--112 & 15,000 & 535 & Two groups \\
Drone & Position (sim.) & 15 & 5 & 2,000 & 27--33 & 3,000 & 37--56 & 15,000 & 223 & Two groups \\
\midrule
Argoverse & Position (0.6 s) & 10 & 1 & 12,810 & 222 & 8,310 & 132 & 11,922 & 67 & Two groups \\
CAMELS-US & Flow (1 day) & 5 & 1 & 16,384 & 288 & 75,253 & 2,035 & 75,234 & 2,125 & Two groups \\
PeMS-BAY & Speed (5 min) & 5 & 1 & 16,384 & 399 & 258,051 & 6,998 & 387,654 & 10,639 & Two groups \\
Solar & Power (10 min) & 5 & 1 & 7,868 & 147 & 7,872 & 251 & 5,251 & 170 & Two groups \\
NOAA GDP & Position (6 h) & 10 & 1 & 8,616 & 198 & 575 & 10 & 1,245 & 49 & Global \\
ECL & Load (1 h) & 5 & 1 & 3,930 & 110 & 3,933 & 58 & 2,626 & 82 & Two groups \\
ETTm1 & Oil temp. (15 min) & 5 & 1 & 1,839 & 32 & 1,839 & 11 & 1,993 & 10 & Global \\
Weather & Air temp. (10 min) & 5 & 1 & 1,573 & 36 & 1,573 & 13 & 1,076 & 3 & Global \\
\bottomrule
\end{tabular*}
\end{table}

\textbf{Simulators.}
Particle and Drone use frozen recurrent predictors \citep{sun2024}. Given 35 planar positions of the first body in Particle, we score the first five of 25 jointly predicted positions. For known-route Drone, we take every third row of a 180-row sequence, giving 60 six-channel observations for predicting 3D positions.

\textbf{Argoverse.}
On Argoverse 1.1 \citep{argo}, we use 20 positions to forecast every 0.6 seconds for three seconds. Ridge regression in heading coordinates (penalty 32) corrects a constant-velocity forecast based on the last five intervals. We group clips by city, 120-second start-time bin and 200-metre grid cell of the last observed ego position. We merge groups sharing an observed ego position and time, then hash them into disjoint splits for predictor fitting, tail reference, shape training and calibration. Testing uses 67\% of eligible validation hash buckets. \texttt{ACCESS.md} gives the split rules.

\textbf{Other forecasts.}
CAMELS-US \citep{newman2014camels,addor} and PeMS-BAY \citep{li} use disjoint targets in time order. On CAMELS-US, per-gauge ridge regression (penalty 10) uses 30 days of flow history, rolling summaries and annual phase. Shape training, calibration and testing span Oct 1999--Sep 2003, Oct 2008--Sep 2010 and Oct 2010--Sep 2012. On PeMS-BAY, per-sensor ridge (penalty 35) uses 12 readings and a weekly speed profile. Forecast features include four neighboring sensors. The 2017 splits span Feb 26--Mar 18, Apr 23--May 6 and May 7--27. From hourly NOAA GDP positions \citep{centurioni2025gdp}, we predict positions every six hours relative to the last fix using four past displacements, speed, location and season. Splits share no buoys.

ETTm1 \citep{informer} and Jena Weather \citep{jena2020} use unit-penalty ridge on 48 lags and chronological blocks with disjoint targets. Solar and ECL \citep{lai2017} use the same regression on sums of 137 and 321 channels, respectively. We split their origins chronologically (60/15/15/10\%) for predictor fitting, shape training, calibration and testing.

\textbf{Fitting details.}
Within each fold, we regress \(\log(\|r\|_2+10^{-9})\) on standardized training features using summed squared loss and a unit ridge penalty on slopes. We floor shared eigenvalues at \(10^{-8}\) times their maximum. We add \(10^{-12}\max\{\operatorname{tr}(G_\theta)/d,10^{-300}\}I\) to \(G_\theta\) before Cholesky factorization, even at \(\lambda=0\).

\textbf{Volume estimation.}
We estimate clipped TAG volumes with four scrambled Sobol designs of 4,096 directions (seeds \(730201+107j\), \(j=0,\ldots,3\)). For varying scales \(s=a(x)^\tau\), we interpolate \(V(s)/s^d\) with a cubic spline at 30 equally spaced quantile levels including endpoints, plus \(0.8\min s\) and \(1.25\max s\). We merge duplicate knots and restore \(s^d\) before averaging. On Drone, the exterior volume ratio divided by \(F\) gives the clipping factor. At 94\% on Argoverse, varying the ordinary volume from zero to its bound in Appendix~\ref{app:derivations} leaves the rounded ratios unchanged.

At 90\%, 14 fits per external method under nominal and PAC ranks yield 84 volumes. We evaluate 28 CopulaCPTS boxes and two ellipsoids analytically. For 54 clipped NLE and MVCS regions, we test membership with eight scrambled Sobol designs. Neither three standard errors nor the change after the last doubling of sample size exceeded 0.994\% of the estimate.

\textbf{Coverage sweep.}
TAG updates projected ranks and minimum counts at each \(c\). Median tail coverage across validation folds must reach \(c-.005\). All methods recalibrate at \(c\). We keep the 90\% CopulaCPTS radii (60/40 split, 800 Adam steps) and MVCS shape (600 Adam steps). NLE uses the nearest 5\% of training origins in feature space, weighting local and global covariances by .95 and .05. Three eligible cases use global cutoffs (Drone 95\%, NOAA GDP 85--86\%).

\textbf{Block bootstrap.}
We group consecutive test paths into disjoint blocks of 20 and sum counts across simulator fits within each block. We resample blocks with replacement 2,000 times (seed 20261201). For each draw we divide total hits by total paths overall and within tails, setting tail coverage to zero for empty tails. Both limits use unrounded 2.5th percentiles. Only the block limits drop incomplete blocks, retaining 11,920 of 11,922 Argoverse paths.

At 90\%, we fix test paths and enumerate all \(5^5\) paired resamples of the five simulator fits. The central 95\% ranges of TAG to TAG-Fixed mean volume ratios are \([0.905,0.988]\) on Particle and \([1.000,4.303]\) on Drone.

\textbf{Argoverse scene bootstrap.}
We reconstruct 1,405 groups from all 11,922 paths without recording IDs. Groups may remain dependent. Each draw samples 1,405 groups with replacement \citep{field2007bootstrap}. We count every path each time its group is drawn. All methods and targets share 20,000 draws (seed 20261201). We pool counts as above.

\textbf{Exact binomial limits.}
For \(k\) hits in \(n\) independent trials, the one-sided lower limit is the \(\gamma\)-quantile of \(\mathrm{Beta}(k,n-k+1)\) if \(k>0\) and zero otherwise \citep{clopper1934}. Table~\ref{tab:argo-sensitivity} uses \(\gamma=.05,.025\) for 95\% and 97.5\% confidence per limit. All checks keep predictions and volumes fixed for three methods at 35 shape-only targets.

\begin{table}[!ht]
\centering
\caption{\textbf{Argoverse shape changes at unit scale with equal overall and tail hit counts.} We exclude ten ties where TAG kept the shared shape. Both methods pass the scene check at all eight targets shown. At 64\%, their hits differ on two paths. Of the seven with identical hits, only \tagmiss{95\%} fails the block check. TAG wins 6/6 under blocks and 6/7 under scenes (Table~\ref{tab:argo-sensitivity}, \emph{Same hits}). Limits refer to TAG.}
\label{tab:argo-matched}
\footnotesize
\setlength{\tabcolsep}{2pt}
\begin{tabular*}{\linewidth}{@{\extracolsep{\fill}}lrrrrrrrr@{}}
\toprule
 & \multicolumn{2}{c}{Hits} & \multicolumn{2}{c}{Block (\%)} & \multicolumn{2}{c}{Scene (\%)} & \multicolumn{2}{c}{Volume saved (\%)}\\
\cmidrule(lr){2-3}\cmidrule(lr){4-5}\cmidrule(lr){6-7}\cmidrule(lr){8-9}
Target & Joint & Tail & Joint & Tail & Joint & Tail & vs.\ TAG-Fixed & vs.\ NLE\\
\midrule
64\% & 8,617 & 58 & 71.46 & 78.12 & 71.23 & 78.02 & 40.56 & \(-40.56\)\\
80\% & 10,233 & 65 & 85.26 & 92.31 & 85.05 & 92.41 & \textbf{76.69} & \textbf{44.88}\\
88\% & 11,004 & 66 & 91.86 & 94.91 & 91.71 & 95.16 & 35.35 & \(-77.35\)\\
91\% & 11,239 & 66 & 93.88 & 94.91 & 93.76 & 95.16 & 54.67 & \(-62.91\)\\
92\% & 11,354 & 66 & 94.87 & 94.91 & 94.77 & 95.16 & 54.98 & 5.35\\
93\% & 11,427 & 66 & 95.51 & 94.91 & 95.43 & 95.16 & 54.03 & \(-6.24\)\\
94\% & 11,513 & 66 & 96.26 & 94.91 & 96.20 & 95.16 & \textbf{76.74} & \textbf{58.29}\\
\tagmiss{95\%} & \tagmiss{11,632} & \tagmiss{66} & \tagmiss{97.28} & \tagmiss{94.91} & 97.27 & 95.16 & \tagmiss{\(-5.21\)} & \tagmiss{\(-77.35\)}\\
\bottomrule
\end{tabular*}
\end{table}

\textbf{Reproduction.}
Run \texttt{python -B verify.py} on a CPU to check archived results without raw data. It repeats resampling, compares matrix reconstructions and recomputes 36 Drone volumes. For Argoverse, run \texttt{argo\_prepare.py} on the labeled training and validation archives (\texttt{ACCESS.md}). Then \texttt{reselect\_argoverse.py} repeats five-fold TAG selection, refitting, PAC calibration and testing before reading reference results. Settings, ranks and hit counts matched exactly at all 46 targets. Relative differences were below \(10^{-9}\) for cutoffs and \(10^{-7}\) for mean volumes. For the other nine datasets, we supply saved outputs for verification. For Drone fit 3, \texttt{drone\_certificate.py} verifies the reversal without test outcomes or numerical integration.

\section{Ablation Study of Rank Selection}\label{app:checks}

\begin{table}[!ht]
\centering
\caption{\textbf{Rank selection at 90\%.} Only the OOF rank varies (nominal or projected PAC). Folds, grid and independent PAC calibration data are fixed. In the 22 fits passing both checks under both rules (\emph{Paired}), the projected rank gives 8 smaller, 9 equal and 5 larger mean volumes. Savings relative to nominal selection follow fit order (Table~\ref{tab:splits} for observational data). \tagmiss{Gray} marks the six excluded fits.}
\label{tab:rankpaired}
\footnotesize
\setlength{\tabcolsep}{3pt}
\begin{tabular*}{\linewidth}{@{\extracolsep{\fill}}llrrrrrl@{}}
\toprule
Cohort & Domain & Fits & Paired & Smaller & Equal & Larger & Volume saved by fit (\%) \\
\midrule
Development & Particle & 5 & 5 & 1 & 2 & 2 & \(-7.31,\ +8.73,\ -27.65,\ 0,\ 0\) \\
& Drone & 5 & 5 & 2 & 1 & 2 & \(-49.20,\ 0,\ -25.20,\ +12.00,\ +99.98\) \\
& Observational & 8 & 3 & 1 & 1 & 1 & \(+3.02,\ \tagmiss{-2.74},\ -0.18,\ 0,\ \tagmiss{0,\ 0,\ +8.78,\ -9.90}\) \\
\midrule
Replication & Particle & 5 & 5 & 3 & 2 & 0 & \(+3.40,\ +49.23,\ +5.42,\ 0,\ 0\) \\
& Drone & 5 & 4 & 1 & 3 & 0 & \(+0.000029,\ 0,\ \tagmiss{-13.77},\ 0,\ 0\) \\
\midrule
\multicolumn{2}{@{}l}{\textbf{Total}} & \textbf{28} & \textbf{22} & \textbf{8} & \textbf{9} & \textbf{5} & \\
\bottomrule
\end{tabular*}
\end{table}

On five new fits per simulator, we tested a fallback that restores the shared shape at the chosen scale when the two-group rule uses the largest OOF tail score (\(j_B=m_B\)). All variants passed both checks, and only three Drone fits changed. Compared with the shared shape, TAG used \(2.845\) times as much volume in one fit and saved 4.01\% and 16.24\% in the other two. The maximum rank alone cannot tell us which shape saves volume, so we retain the original selector in the main experiments.